\documentclass[conference]{IEEEtran}
\IEEEoverridecommandlockouts
\usepackage{cite}
\usepackage{amsmath,amssymb,amsfonts}
\usepackage{graphicx}
\usepackage{textcomp}
\usepackage{xcolor}
\usepackage{booktabs}
\usepackage{array}
\usepackage[caption=false,font=footnotesize]{subfig}
\usepackage{balance}
\usepackage{algorithm}
\usepackage{algpseudocode}
\graphicspath{{figures/}}
\newcommand{\standardpanelheight}{5.00cm}
\floatname{algorithm}{Algorithm}
\algrenewcommand\algorithmicindent{1.4em}
\def\BibTeX{{\rm B\kern-.05em{\sc i\kern-.025em b}\kern-.08em
    T\kern-.1667em\lower.7ex\hbox{E}\kern-.125emX}}

\renewcommand{\baselinestretch}{0.95}    
\begin{document}
\title{3D Indoor Space Sizing for Drone Flight Planning Using Stereoscopic Imagery \thanks{This work was presented as "3D Indoor Space Sizing for Drone Flight Planning Using Stereoscopic Imagery" in Proc. of IEEE MIT Undergraduate Research Technology Conference  (MIT URTC) 2026, Cambridge, MA, October 9-11, 2026. Corresponding author: T. Chimuka, E-mail: ttc@njit.edu.}}
\author{
\IEEEauthorblockN{Tendai Chimuka\IEEEauthorrefmark{1},
Yihan Xu\IEEEauthorrefmark{2}, Ziqian Dong\IEEEauthorrefmark{2},
and Roberto Rojas-Cessa\IEEEauthorrefmark{1}}
\IEEEauthorblockA{\IEEEauthorrefmark{1} Networking and Intelligent Systems Laboratory, Dept. of Electrical and Computer Engineering, \\ New Jersey Institute of Technology,
Newark, NJ 07102}
\IEEEauthorblockA{\IEEEauthorrefmark{2}Networking and Innovation Laboratory, Dept. of Electrical and Computer Engineering, \\ New York Institute of Technology,
New York, NY 10023}
}
\maketitle
\begin{abstract}
Indoor uncrewed aerial vehicles (UAVs) require local perception of the surroundings where satellite GPS signal is unavailable. Although LiDAR-based system is a popular alternative, it adds cost, power demand, and payload mass. Therefore, we resort to using stereoscopic images to detect obstacles and retrieve distance measurements from the images to determine hazards and 3D space available for indoor flight. The experimental work is based on two Logitech C615 webcams, separated by 0.25~m, that capture $1280 \times 720$ image pairs. After calibration and rectification, dense disparity is converted into metric depth and a three-dimensional point cloud. The reconstruction estimates visible dimensions, obstacle locations, opening widths, and flight clearances. Experiments compare these estimates with physical measurements and examine the effects of range, lighting, surface texture, and stereo-matching quality. The study assesses whether consumer cameras can provide useful local spatial information for indoor UAV path planning.
\end{abstract}

\section{Introduction}
Indoor Uncrewed Autonomous Vehicles (UAVs) need on-the-fly perception to detect obstacles, judge clearances, and plan a safe path when satellite navigation is unavailable. Existing platforms use Light Detection and Ranging (LiDAR) with inertial sensors, cameras, and a compute board for localization and navigation which is prohibitive for small airframe due to the cost, weight and energy consumption. 

Stereo vision recovers depth from the disparity between two images captured at a given distance~\cite{scharstein2002}. The calibrated disparities become a point cloud of any surface that both cameras can see. However, the accuracy decreases with range and degrades further under poor lighting, weak or repetitive textures, and around reflections and occlusions.

This study tests whether the use of a low-cost webcam for indoor UAV navigation using stereo vision with two Logitech C615 webcams fixed on a 0.25~m base is sufficient to measure indoor spaces from $1280 \times 720$ pixel images. The pipeline runs ChArUco calibration, rectification, dense stereo matching, metric-depth conversion, and point-cloud reconstruction, and reports the visible size of a selected region. We present the working principle, test setup, and compare the reconstruction error under different indoor lighting and texture.    

\section{Related Work}
Autonomous flight without Global Positioning System (GPS) in obstacle cluttered environments has been extensively investigated. Mohta et al.~\cite{mohta2018} integrated sensing, state estimation, mapping, and control for fast quadrotor flight. Zhou et al.~\cite{zhou2019} generated trajectories for aggressive flight in constrained spaces, and Kong et al. \cite{kong2021} detected and avoided small dynamic obstacles onboard. These studies confirm the value of local three-dimensional perception using onboard sensing and computing. 
Open-source visual-inertial simultaneous localization and mapping (SLAM) such as ORB-SLAM3~\cite{campos2021} has made the state-estimation part of the problem widely reproducible, leaving depth sensing as the remaining cost driver on a small platform.

Dense two-frame stereo has a standard taxonomy and benchmark \cite{scharstein2002}. Within it, semi-global matching (SGM) provides dense depth at a lower cost than fully global optimization \cite{hirschmuller2008}. Later work targeted real-time execution: Gehrig and Rabe on multicore CPUs \cite{gehrig2010}, Haller and Nedevschi \cite{haller2010}, Banz et al. \cite{banz2011} on GPUs, and Spangenberg et al. \cite{spangenberg2014} through CPU parallelization. This line of work identified matching speed as a bottleneck. Learned matchers, such as RAFT-Stereo \cite{lipson2021} now lead the public benchmarks, at a computational cost that is harder to justify on a small drone. Our study focuses on the feasibility of low-cost stereo 3D reconstruction using consumer webcams  indoors. 

\section{Proposed Methodology}
\label{sec:methodology}

\subsection{System Architecture}
\begin{figure}[!t]
    \centering
    \parbox[c][\standardpanelheight][c]{0.8\columnwidth}{\centering
    \includegraphics[width=\linewidth,height=\standardpanelheight,keepaspectratio]{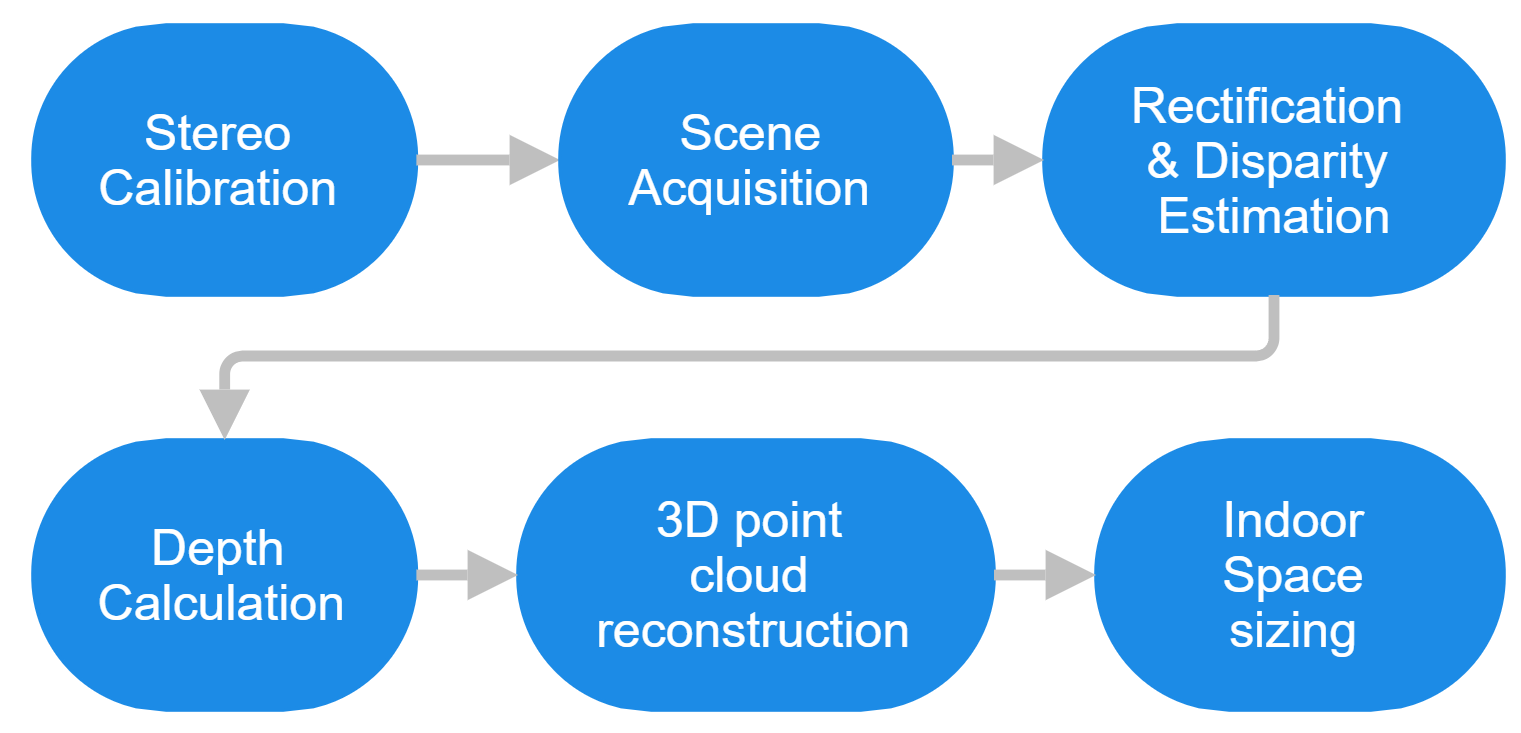}}
    \caption{Pipeline for the proposed stereo-vision method.}
    \label{fig:system_overview}
\end{figure}

The proposed stereo-vision system has two cameras on a rigid mount with roughly parallel optical axes to fix their relative pose after calibration.
The pipeline as shown in Fig.~\ref{fig:system_overview} rectifies each pair, estimates disparity, converts it to metric depth, and back-projects the valid pixels into a colored point cloud. From that point cloud we read the visible size of a selected region and the clearance from the camera to the nearest visible surface in each direction. 

\begin{table}[!ht]
\caption{Terminology and Parameter Definitions}
\label{tab:variables}
\centering
\scriptsize
\setlength{\tabcolsep}{3pt}
\renewcommand{\arraystretch}{1.00}
\begin{tabular}{
|c|c|c|}
\hline
\textbf{Parameter} & \textbf{Symbol} & \textbf{Unit} \\
\hline
Rectified focal lengths & $f_x,f_y$ & px \\
\hline
Stereo-camera baseline & $B$ & m \\
\hline
Horizontal image coordinates & $x_L,x_R$ & px \\
\hline
Disparity & $d$ & px \\
\hline
Image-pixel coordinates & $u,v$ & px \\
\hline
Rectified principal point & $c_x,c_y$ & px \\
\hline
Three-dimensional point coordinates & $X,Y,Z$ & m \\
\hline
Lower and upper percentile limits & $L,U$ & Dimensionless \\
\hline
Visible width, height, and depth & $W,H,D$ & m \\
\hline
Visible bounding volume & $V$ & m$^3$ \\
\hline
Actual and estimated depth & $\begin{array}{c}Z_{\mathrm{actual}},\\ Z_{\mathrm{estimated}}\end{array}$ & m \\
\hline
Absolute and percentage depth errors & $e_Z,e_{Z,\%}$ & m, \% \\
\hline
Disparity and depth uncertainty & $\delta d,\delta Z$ & px, m \\
\hline
Disparity search bounds & $d_{\min},d_{\max}$ & px \\
\hline
\end{tabular}
\end{table}

\subsection{Stereo Geometry}
\begin{figure}[!t]
    \centering
    \subfloat[Stereo-camera geometry.\label{fig:stereo_geometry}]{%
        \parbox[c][\standardpanelheight][c]{0.47\columnwidth}{\centering
        \includegraphics[width=\linewidth,height=\standardpanelheight,keepaspectratio]{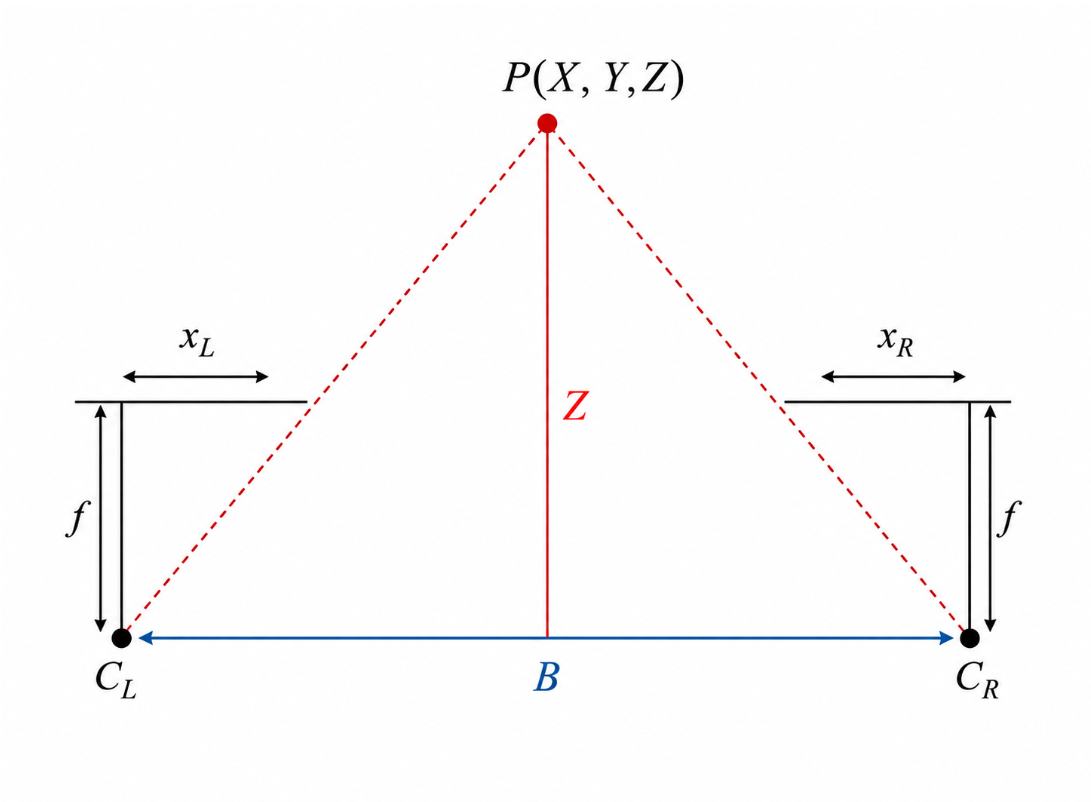}}}
    \hfill
    \subfloat[Similar triangles.\label{fig:similar_triangles}]{%
        \parbox[c][\standardpanelheight][c]{0.47\columnwidth}{\centering
        \includegraphics[width=\linewidth,height=\standardpanelheight,keepaspectratio]{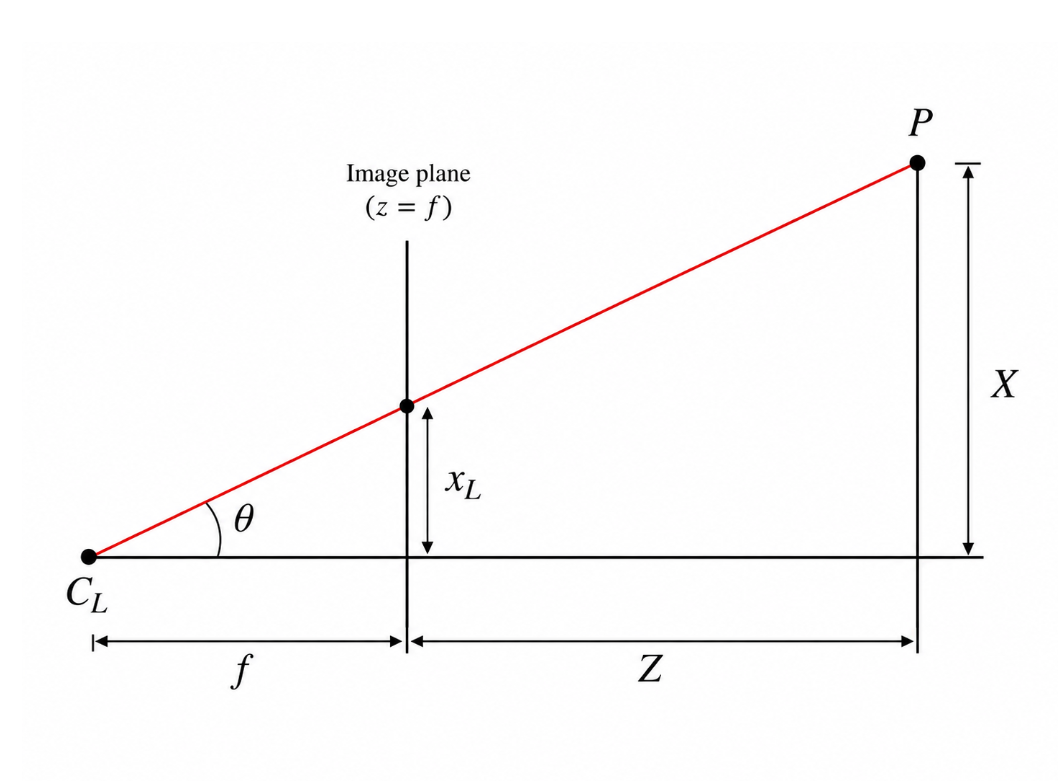}}}
    \caption{Stereo geometry and similar-triangle depth derivation.}
    \label{fig:stereo_derivation}
\end{figure}

The working principle of stereo geometry is shown in Fig.~\ref{fig:stereo_derivation}. Table \ref{tab:variables} lists the definition of variables used in this paper. For parallel rectified cameras with focal length $f_x$ and baseline $B$, let $(X,Y,Z)$ be a point relative to the left camera. After subtracting the principal point, similar triangles can be expressed as:
\begin{align}
    \frac{x_L}{f_x} = \frac{X}{Z},~
    \frac{x_R}{f_x} = \frac{X-B}{Z}.
\end{align}
The disparity between the projected coordinates is:
\begin{align}
    d &= x_L-x_R
    \label{eq:disparity} 
      = \frac{f_xX}{Z}-\frac{f_x(X-B)}{Z}
      = \frac{f_xB}{Z}.
\end{align}
The forward depth is:
\begin{equation}
    Z = \frac{f_xB}{d},
    \label{eq:depth}
\end{equation}
where $f_x$ and $d$ are measured in pixels and $B$ is measured in meters. Larger disparities mean nearer points. The sign of $d$ matters, because a scene point appears further to the right in the left image than in the right image, so $d$ must be positive. A negative value of $d$ means the views have been swapped, and one-directional matcher will then find nothing.
Differentiating (\ref{eq:depth}) gives the depth error caused by a disparity error $\delta d$,
\begin{equation}
    \delta Z = \frac{Z^{2}}{f_x B}\,\delta d.
    \label{eq:depth_uncertainty}
\end{equation}
The error grows with the square of the range. For this rig ($f_x=1089.4$~px, $B=0.25$~m), a half-pixel matching error is 1.8~mm at 1~m, 29~mm at 4~m, and 118~mm at 8~m. Eq. (\ref{eq:depth_uncertainty}) therefore sets the useful operating range of the rig. 
For pixel $(u,v)$, the back-projection in the left-camera frame gives:
\begin{align}
    X = \frac{(u-c_x)Z}{f_x},~
    Y = \frac{(v-c_y)Z}{f_y},
 \label{eq:backprojection}
\end{align}
where $(c_x,c_y)$ is the principal point and $f_x,f_y$ are the rectified focal lengths. Applying these to each valid disparity reconstructs the scene.

\subsection{Calibration and Rectification}

We capture ChArUco pairs with the board at different positions and orientations. The board pairs a checkerboard with ArUco fiducial markers \cite{garrido2014}; thus, the corner identity survives partial and oblique views. We then calibrate each camera for intrinsic and lens distortion using Zhang's method \cite{zhang2000}. Stereo calibration finds the rotation and translation between the cameras, and rectification aligns matching points on the same row of the image.

To complete the calibration, we check the frame coverage and the camera used for capturing and the rectification residue. Because the distortion model is fitted only where the board is seen, we report the fraction of the image radius the board reached.
Next, we confirm which camera is used for the captured image. The operating-system camera indices can change between sessions; therefore, we infer the left--right order from the sign of the board disparity rather than from the device index or file name.
Finally, we measure the rectification residual, the median vertical difference between matched ChArUco corners. Block matching compares an $n \times n$ window along a single row, so a residual near $n/2$ leaves the matcher comparing different surfaces while still returning a confident answer.

\subsection{Disparity and Depth Estimation}
\begin{figure}[!t]
    \centering
    \subfloat[Colorized disparity map.\label{fig:disparity_map}]{%
        \parbox[c][\standardpanelheight][c]{0.47\columnwidth}{\centering
        \includegraphics[width=\linewidth,height=\standardpanelheight,keepaspectratio]{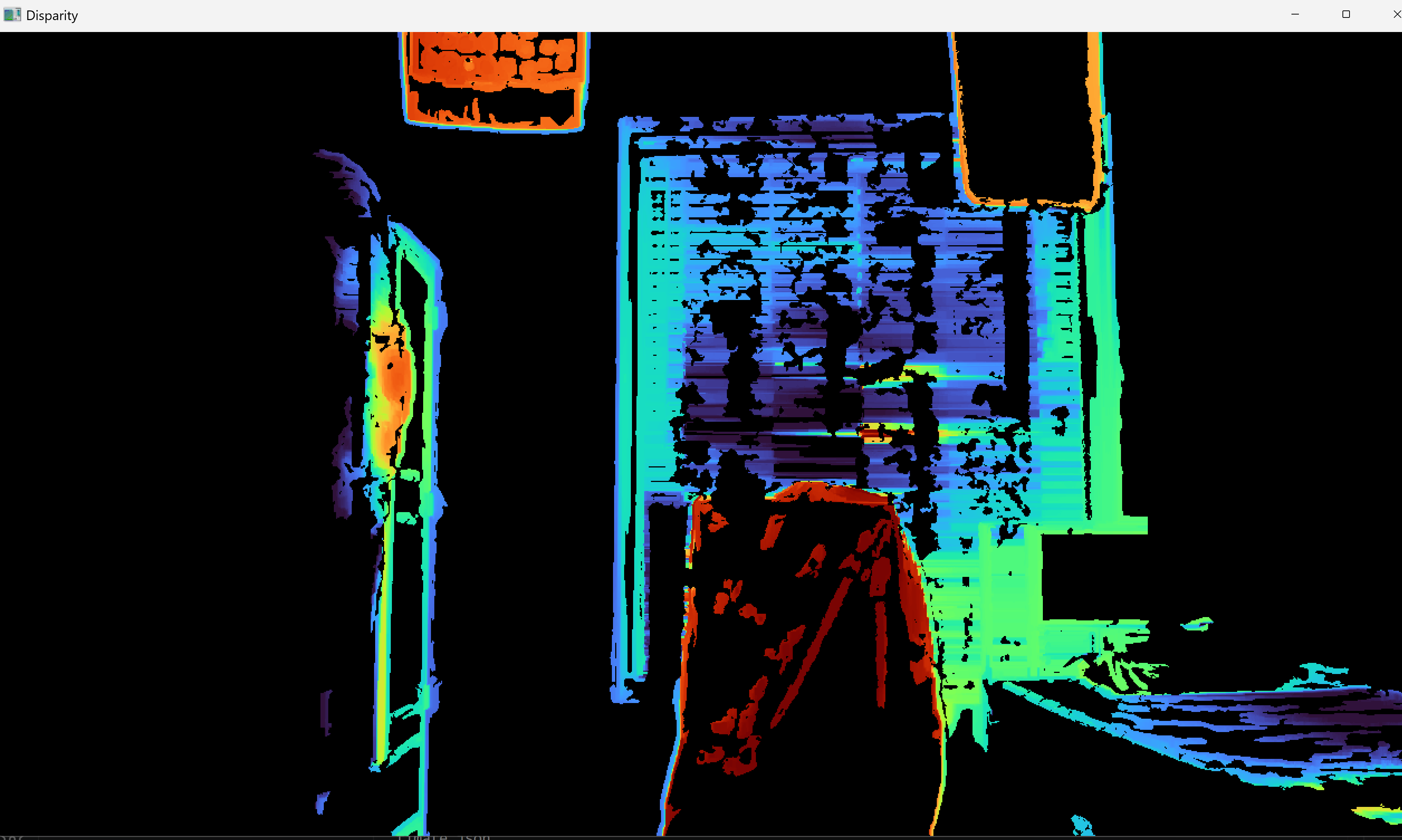}}}
    \hfill
    \subfloat[Filtered metric-depth map.\label{fig:depth_map}]{%
        \parbox[c][\standardpanelheight][c]{0.47\columnwidth}{\centering
        \includegraphics[width=\linewidth,height=\standardpanelheight,keepaspectratio]{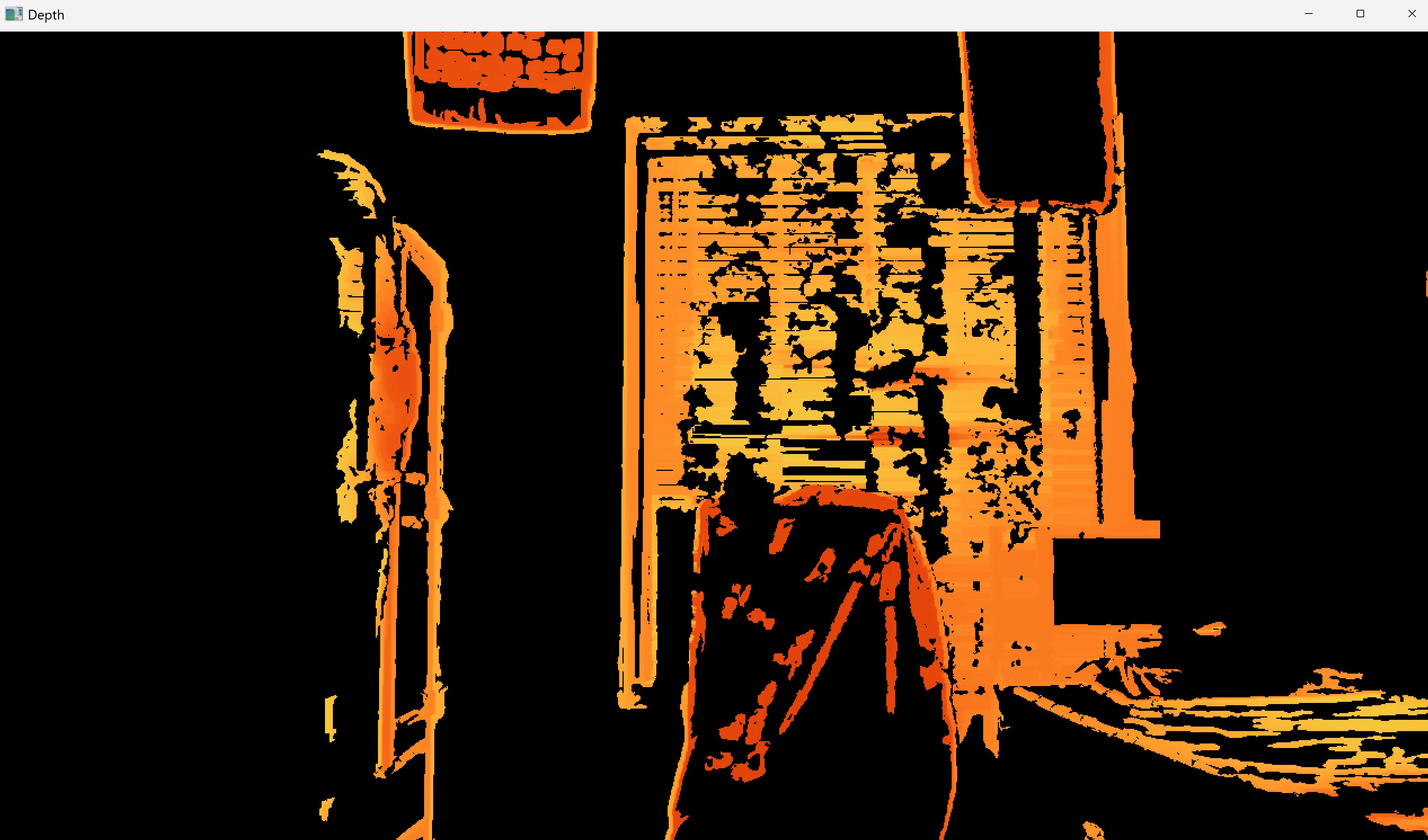}}}
    \caption{Dense disparity and depth-estimation outputs.}
    \label{fig:disparity_depth}
\end{figure}

The matching is done through OpenCV StereoSGBM, based on Hirschm\"uller's semi-global method \cite{hirschmuller2008}. For each pixel it searches along the matching row in the other image and records the horizontal offset of the best-matching local pattern as the disparity.
We derive the search range from the depth range of interest rather than fixing it in advance. Inverting (\ref{eq:depth}):
\begin{equation}
    d_{\min} = \frac{f_x B}{Z_{\max}}, \qquad
    d_{\max} = \frac{f_x B}{Z_{\min}}.
    \label{eq:search_range}
\end{equation}
A pixel at column $u$ can only be matched if $u > d_{\max}$, so the leftmost column, $d_{\max}$, of every row are discarded; at 1280~px, a 512-px range loses 40\% of the frame before matching starts. A wide range also admits matches at physically infeasible depths and it sets to the closest measurable surface: with $d_{\max}=512$~px, objects at or farther than 0.53~m can be detected and measured. We therefore run a half-resolution pass to find which disparities the scene contains, then search only that range at full resolution.
Several checks remove bad matches. A uniqueness check rejects matches whose best candidate is not clearly better than the rest, speckle filtering removes small inconsistent patches, and a left--right consistency check rejects pixels that are in conflict (with feasible distances) by more than one pixel. Pixels with too little local contrast, pixels that are saturated to black, and pixels where the rectification map falls outside the source image are not feasible to detect. Depths outside the range in (\ref{eq:search_range}) are discarded. The colored disparity map and generated depth map are shown in Fig. \ref{fig:disparity_depth}. Table IV shows the limits and parameters of the semi-global method

\subsection{Point-Cloud Reconstruction and Space Sizing}

We convert each pixel with a valid disparity into left-camera coordinates using (\ref{eq:depth}) and (\ref{eq:backprojection}), and take its color from the left image. Invalid, nonfinite, and out-of-range points are removed. The rest pass through a local depth-consistency filter, are averaged onto a 2~cm voxel grid, and are stripped of points with too few neighbors.
To measure the space, we use lower and upper percentiles of the coordinates instead of the extremes, which reduces the effect of outliers (bad points). The visible extents are:
\begin{align}
    W &= X_{U}-X_{L},
    \label{eq:width} \\
    H &= Y_{U}-Y_{L},
    \label{eq:height} \\
    D &= Z_{U}-Z_{L},
    \label{eq:depth_extent}
\end{align}
where $W$, $H$, and $D$ are the visible width, height, and depth, and $L$ and $U$ are the chosen percentile limits. The bounding volume is:
\begin{equation}
    V = WHD.
    \label{eq:volume}
\end{equation}
This is the extent of the visible points and not the room volume. When both floor and ceiling are visible, the room height is estimated as the distance between the two fitted planes, rather than considering it a single surface. We exclude surfaces seen within $25^{\circ}$ of edge-on, because depth error stretches along their length. Modeling a full room would need extra viewpoints, pose estimation, and multi-frame fusion.

\begin{algorithm}[!t]
\caption{Stereo reconstruction and space sizing}
\label{alg:stereo_pipeline}
\small
\begin{algorithmic}[1]
    \State \textbf{Input:} Stereo image pairs and calibration data
    \State \textbf{Output:} Depth map, point cloud, and visible dimensions
    \Statex
    \State Load camera matrices and rectification maps
    \For{each left and right image pair}
        \State Find the true left--right order from the disparity sign
        \State Rectify both images; check the epipolar residual
        \State Convert to grayscale and enhance contrast
        \State Set $[d_{\min},d_{\max}]$ from $[Z_{\min},Z_{\max}]$ by (\ref{eq:search_range})
        \State Compute disparity with StereoSGBM
        \For{each pixel in the disparity map}
            \If{disparity is positive, finite, and consistent}
                \State Compute $Z \gets f_xB/d$
                \If{depth is inside the valid range}
                    \State Back-project pixel to $(X,Y,Z)$
                    \State Save 3D point and left-image color
                \EndIf
            \EndIf
        \EndFor
        \State Remove invalid and isolated 3D points
        \State Compute lower and upper percentiles
        \State Compute $W$, $H$, $D$, and $V$
    \EndFor
\end{algorithmic}
\end{algorithm}

\section{Preliminary Results}
\label{sec:results}

\subsection{Experimental Configuration}
\begin{figure}[!t]
    \centering
    \parbox[c][\standardpanelheight][c]{0.72\columnwidth}{\centering
    \includegraphics[width=\linewidth,height=\standardpanelheight,keepaspectratio]{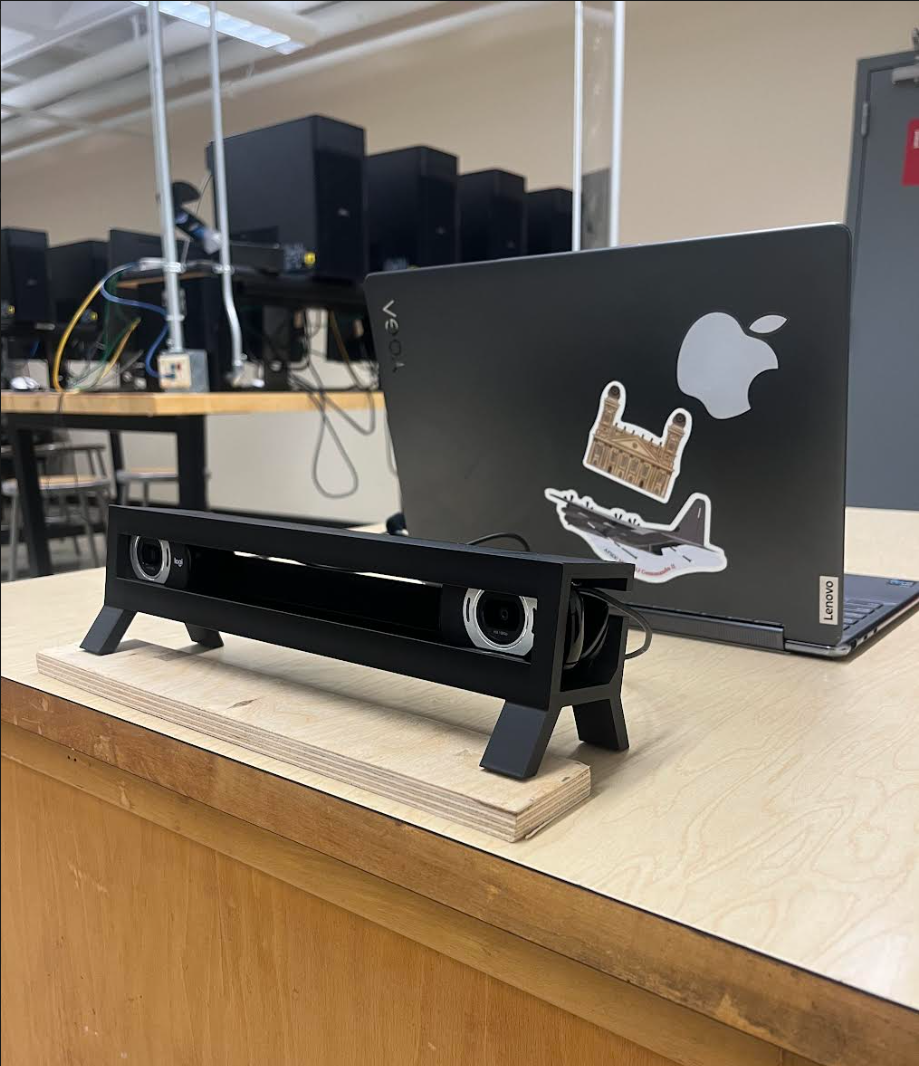}}
    \caption{Stereo test arrangement and ground-truth measurements.}
    \label{fig:experimental_setup}
\end{figure}

The prototype uses two Logitech C615 cameras, in a 3D printed frame, with a measured 0.25~m baseline and captures $1280 \times 720$ stereo pairs, as shown in Fig.~\ref{fig:experimental_setup}. We used an Intel i9-10900K workstation with 32~GB of memory and an RTX 3080, and a Lenovo Yoga 9i with an i7-1360P, 16~GB of memory, and Iris Xe graphics. The OpenCV/NumPy implementation handles rectification, StereoSGBM matching, depth conversion, and point-cloud reconstruction.  

\subsection{Calibration and Rectification Results}

\begin{figure}[!t]
    \centering
    \subfloat[ChArUco calibration detection.\label{fig:charuco}]{%
        \parbox[c][\standardpanelheight][c]{0.47\columnwidth}{\centering
        \includegraphics[width=\linewidth,height=\standardpanelheight,keepaspectratio]{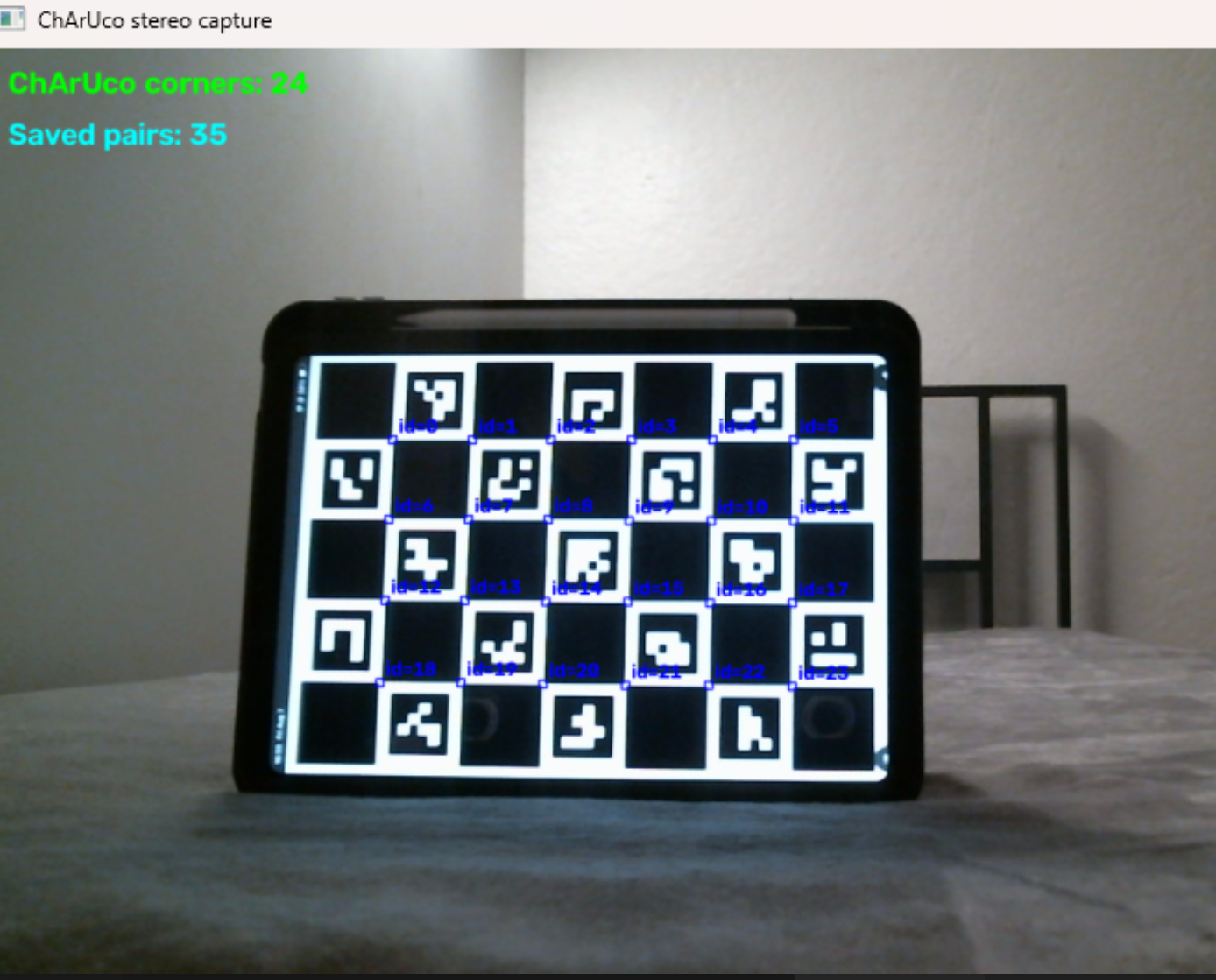}}}
    \hfill
    \subfloat[Rectified image with epipolar alignment lines.\label{fig:rectified_alignment}]{%
        \parbox[c][\standardpanelheight][c]{0.47\columnwidth}{\centering
        \includegraphics[width=\linewidth,height=\standardpanelheight,keepaspectratio]{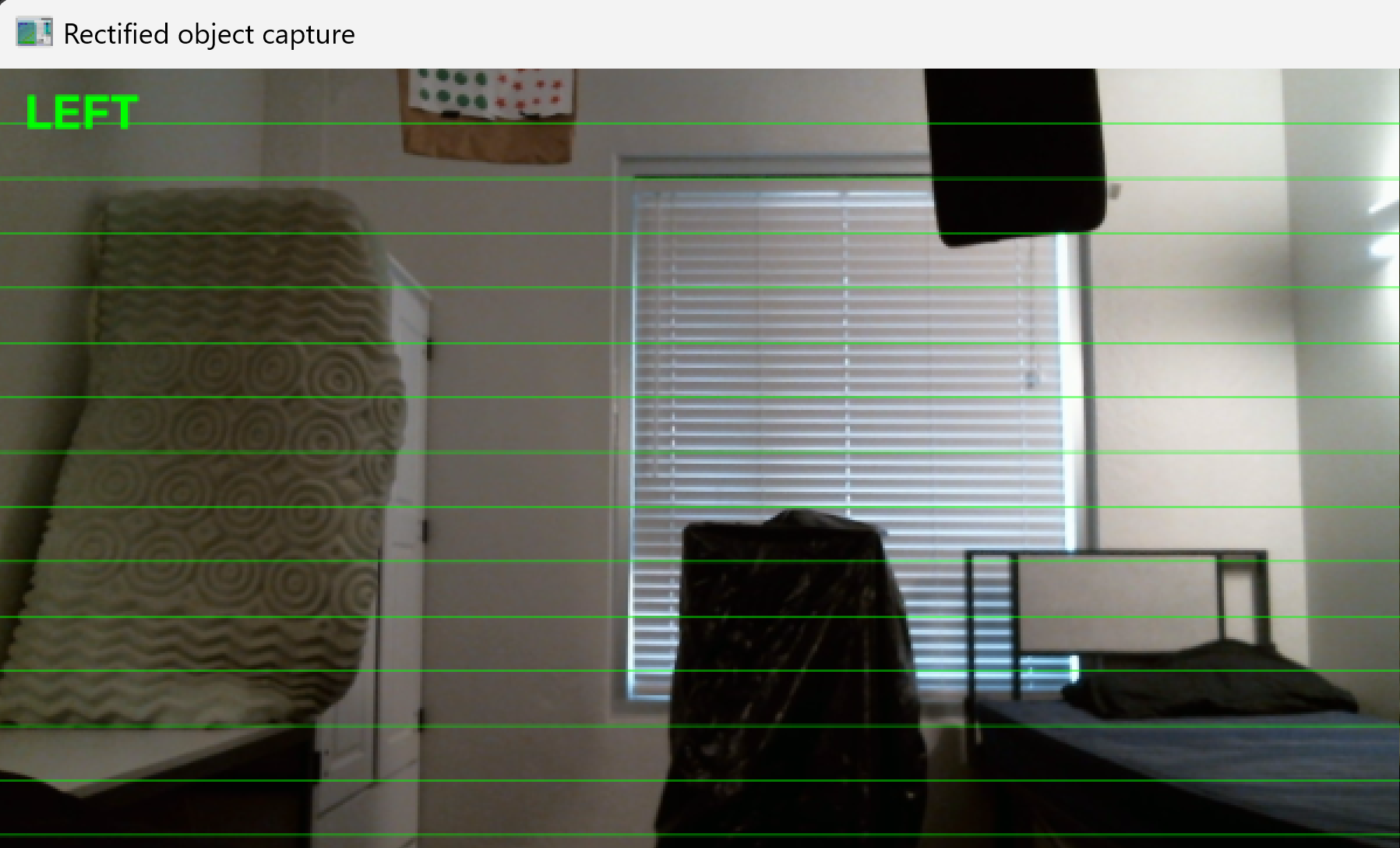}}}
    \caption{Calibration and rectification outputs.}
    \label{fig:calibration_rectification}
\end{figure}

Stereo calibration uses 35 ChArUco image pairs. The left, right, and stereo RMS reprojection errors were 0.1025, 0.1022, and 0.2493~px, respectively. Rectification gave a focal length of 1089.4-px and a horizontal field of view $60.87^{\circ}$, with a median epipolar residual of 0.49~px. Table~\ref{tab:calibration} lists the results and Fig.~\ref{fig:calibration_rectification} shows the calibration and alignment outputs.
These numbers are supported by the board reached only 37\% of the image radius in the weaker camera, so the distortion model is extrapolated over most of the frame despite the low re-projection error. Metric depth uses the measured baseline, with the calibrated baseline kept as a consistency check. These values are provisional until we recapture with better board coverage.
\begin{table}[t]
\caption{Stereo Calibration Results}
\label{tab:calibration}
\centering
\footnotesize
\begin{tabular}{@{}lr@{}}
\toprule
\textbf{Parameter} & \textbf{Value} \\
\midrule
Accepted stereo pairs & 35 \\
Image resolution & $1280 \times 720$ px \\
Left-camera RMS error & 0.1025 px \\
Right-camera RMS error & 0.1022 px \\
Stereo RMS error & 0.2493 px \\
Median epipolar residual & 0.49 px \\
Measured baseline & 0.2500 m \\
Calibrated baseline & 0.2453 m \\
Baseline difference & 1.9\% \\
Rectified focal length & 1089.4 px \\
Rectified horizontal FOV & $60.87^{\circ}$ \\
Radial target coverage (weaker camera) & 37\% \\
\bottomrule
\end{tabular}
\end{table}

\subsection{Validation Against a Known Reference}
We rendered a stereo pair of a computer-generated room of known size, with surface texture, vignetting, and sensor noise, and ran it through the same code as for the real captures. This approach isolates the error from the reconstruction process. Table~\ref{tab:synthetic} lists the results. All three dimensions are within 1\%, and the median depth error is 16.9~mm with a 95th percentile of 34.0~mm. The pipeline recovers all five visible room surfaces as correctly oriented planes and returns depth for 89.0\% of the frame. Setting the search range from (\ref{eq:search_range}) instead of using a fixed wide range raised depth completeness on this scene from 21.4\% to 89.0\%. Therefore, the reconstruction is not an actual limitation.

\begin{table}[t]
\caption{Reconstruction Accuracy on a Generated Room of Known Size}
\label{tab:synthetic}
\centering
\footnotesize
\begin{tabular}{@{}lrrr@{}}
\toprule
\textbf{Quantity} & \textbf{Reference} & \textbf{Estimate} & \textbf{Error} \\
\midrule
Room width & 4.000 m & 4.007 m & 0.18\% \\
Room height & 2.600 m & 2.597 m & 0.11\% \\
Camera-to-wall distance & 4.000 m & 4.031 m & 0.77\% \\
\midrule
Median depth error & \multicolumn{3}{r}{16.9 mm} \\
95th-percentile depth error & \multicolumn{3}{r}{34.0 mm} \\
Depth completeness & \multicolumn{3}{r}{89.0\%} \\
Planar surfaces recovered & \multicolumn{3}{r}{5 of 5} \\
\bottomrule
\end{tabular}
\end{table}

\subsection{Observed Failure Conditions}

\begin{figure}[!t]
    \centering
    \subfloat[Colored three-dimensional point cloud.\label{fig:point_cloud}]{%
        \parbox[c][\standardpanelheight][c]{0.47\columnwidth}{\centering
        \includegraphics[width=\linewidth,height=\standardpanelheight,keepaspectratio]{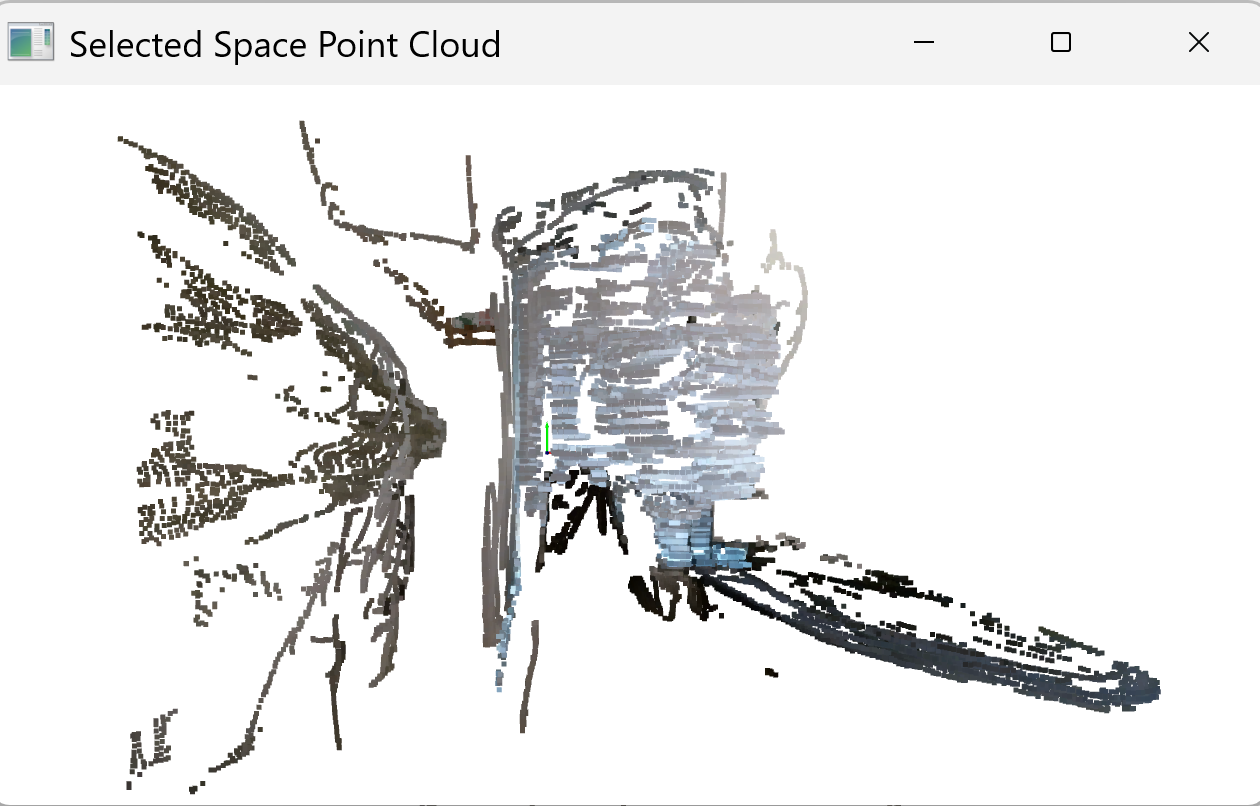}}}
    \hfill
    \subfloat[Estimated dimensions and bounding volume.\label{fig:space_sizing}]{%
        \parbox[c][\standardpanelheight][c]{0.47\columnwidth}{\centering
        \includegraphics[width=\linewidth,height=\standardpanelheight,keepaspectratio]{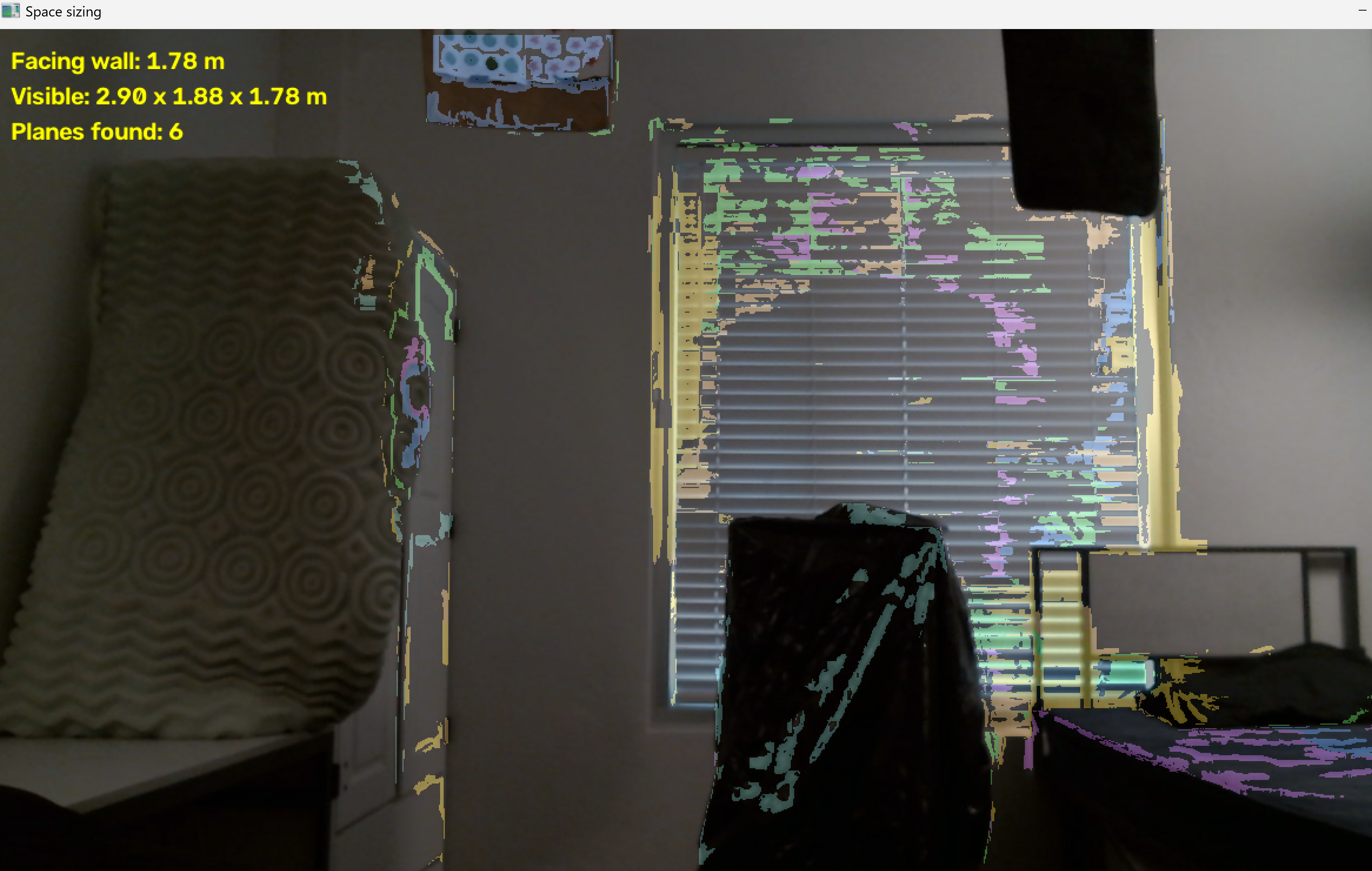}}}
    \caption{Three-dimensional reconstruction and visible-space sizing.}
    \label{fig:pointcloud_sizing}
\end{figure}

The captures in a furnished bedroom returned depth for only 3.8\% of the frame, versus 89.0\% for the generated scene. Only 27\% of pixels had a local intensity standard deviation of at least three gray levels, versus 99.8\% for the generated room, and 9\% were crushed to black; the most textured region, a set of window blinds, has horizontal stripes that do not help matching along a row. The rig also moved after calibration: a disturbed pair rectified with a 39~px vertical offset, a rotation of approximately $2^{\circ}$, and a scene-based correction reduced it only to 2.33~px. 
Fig.~\ref{fig:pointcloud_sizing} shows the point cloud and sizing output.

\begin{figure}[!t]
    \centering
    \includegraphics[width=0.7\columnwidth]{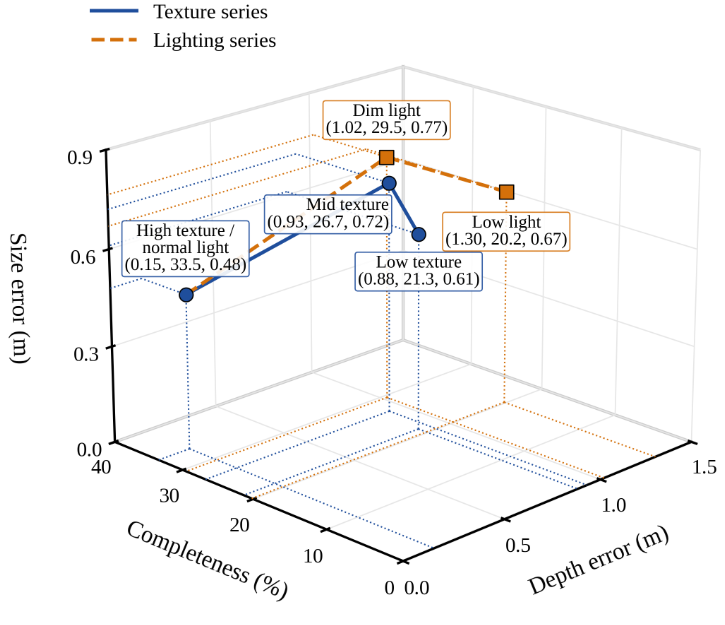}
    \caption{Depth error, depth completeness, and size error under different high, medium, and low light and texture conditions, respectively.} 
    \label{fig:accuracy_3d}
\end{figure}

To separate texture from lighting, we captured a room of $3.2 \times 3.1 \times 3.0$~m ($W \times H \times D$) at three texture levels and three lighting levels. High texture under normal light was captured by both series. The depth error is the absolute difference between the reconstructed $D$ and 3.0~m, and the size error is the mean absolute error of $W$ and $H$. Table~\ref{tab:scene_accuracy} lists the results and Fig.~\ref{fig:accuracy_3d} places each condition by its depth error, completeness, and size error.

\begin{table}[t]
\caption{StereoSGBM Parameters}
\label{tab:sgbm}
\centering
\footnotesize
\begin{tabular}{@{}ll@{}}
\toprule
\textbf{Parameter} & \textbf{Value} \\
\midrule
Disparity search range & from (\ref{eq:search_range}), adaptive \\
Block size & 9 px \\
Uniqueness ratio & 12 \\
Speckle window size & 200 px \\
Speckle range & 2 \\
Left--right maximum difference & 1 px \\
Minimum local intensity std. dev. & 3 gray levels \\
Nominal depth range & 0.60--10.00 m \\
\bottomrule
\end{tabular}
\end{table}

\begin{table}[t]
\caption{Reconstruction Accuracy Under Controlled Texture and Lighting}
\label{tab:scene_accuracy}
\centering
\footnotesize
\setlength{\tabcolsep}{4pt}
\begin{tabular}{@{}lrrrr@{}}
\toprule
\textbf{Condition} & \textbf{Depth err.} & \textbf{Size err.} & \textbf{Compl.} & \textbf{Points} \\
 & \textbf{(m)} & \textbf{(m)} & \textbf{(\%)} & \\
\midrule
Texture, high$^{\ast}$ & 0.15 & 0.48 & 33.5 & 31\,628 \\
Texture, mid$^{\dagger}$ & 0.93 & 0.72 & 26.7 & 22\,554 \\
Texture, low$^{\dagger}$ & 0.88 & 0.61 & 21.3 & 22\,422 \\
Lighting, normal$^{\ast}$ & 0.15 & 0.48 & 33.5 & 31\,628 \\
Lighting, dim & 1.02 & 0.77 & 29.5 & 36\,070 \\
Lighting, low$^{\dagger}$ & 1.30 & 0.67 & 20.2 & 21\,452 \\
\bottomrule
\multicolumn{5}{@{}p{0.95\columnwidth}@{}}{\scriptsize One capture per condition. $^{\ast}$Same capture. $^{\dagger}$Extents measured over a selected region; the others over the full point cloud.}
\end{tabular}
\end{table}

\subsection{Discussion}
For consumer webcams in ordinary rooms, the conditions of the captured images significantly impact the reconstruction errors. 
As shown in Fig.~\ref{fig:accuracy_3d}, going from high to low texture lowers completeness from 33.5\% to 21.3\%, from normal to low light lowers completeness to 20.2\%, and depth error rises from 0.15~m to between 0.88 and 1.30~m. Both series leave the same corner of the plot and move in the same direction, and the texture check rejected more pixels than any other check in every capture, which suggests that dim light degrades depth, mainly by affecting usable texture. 
Board coverage during calibration, keeping the rig still between calibration and capture, and having enough scene detail each matter far more than the algorithm error, as shown in Table~\ref{tab:synthetic}. In practical applications, a stereo rig needs feedback about obsolete calibration. 
Continuous self-calibration, which tracks the camera parameters online instead of trusting a one-time calibration, is a more reliable alternative \cite{dang2009}. Because stereo cannot recover details that are not in the scene, projecting a pattern onto the scene would remove the texture problem at low cost and power, as Konolige et al.~\cite{konolige2010} demonstrated for indoor stereo. 

\section{Conclusions}
\label{sec:conclusion}
We reported our work on a low-cost stereo system built from two Logitech C615 cameras, StereoSGBM, metric-depth conversion, and percentile-based point-cloud sizing. In a test environment with known dimensions the pipeline recovers width to within 0.18\%, height to within 0.11\%, and camera-to-wall distance to within 0.77\%, which shows the reconstruction is not the limiting factor. Early real captures point instead to calibration coverage, rig movement after calibration, and scene texture, and we give a measurable check for each.
The next step is a full accuracy test with controlled capture, comparing estimated depths and dimensions against tape-measured ground truth.
We will plot errors against range and compare them with (\ref{eq:depth_uncertainty}) across textured, textureless, repetitive, reflective, and dimly lit scenes, reporting depth completeness besides accuracy. Every capture will be screened first with the checks in Section~\ref{sec:methodology}. The pipeline then moves onto drone hardware with synchronized cameras, where indoor flights can measure latency, power draw, and obstacle clearance. Adding pose estimation and multi-frame fusion would extend local sizing into a usable map.

\balance

\end{document}